\documentclass[10pt,twocolumn,letterpaper]{article}

\usepackage[pagenumbers]{cvpr} %
\newcommand{\myparagraph}[1]{\vspace{0pt}\noindent{\bf #1}}

\newtheorem{assumption}{Assumption}

\usepackage{microtype}
\usepackage{needspace}
\AtBeginEnvironment{assumption}{\Needspace{4\baselineskip}}

\definecolor{cvprblue}{rgb}{0.21,0.49,0.74}
\usepackage[pagebackref,breaklinks,colorlinks,allcolors=cvprblue]{hyperref}

\def\confName{CVPR}
\def\confYear{2027}

\title{Mitigating Feature Suppression in JEPA through Temporal Discrimination and Difficulty Prediction}

\author{Adarsh Kappiyath \qquad Xiatian Zhu \qquad Lu Yin\\
University of Surrey
}

\begin{document}
\maketitle
\begin{abstract}
Joint Embedding Predictive Architectures (JEPAs) learn representations through latent-space prediction, but can favor easy-to-predict features while suppressing other task-relevant information. Prior approaches to mitigate feature suppression are typically modality-specific and either use supervised signals or rely on pixel-derived signals. In contrast, we present a unified self-supervised framework for images and videos that supplements representation learning with auxiliary classification objectives with supervisory targets derived from temporal proximity and the model's own alignment errors. For video, temporal discrimination (TD) classifies whether two frames from the same sequence are adjacent or distant, encouraging the encoder to retain features that change over time. For images, where temporal structure is unavailable, Corrective Attribute Recovery via Error (CARE) trains an auxiliary classifier to predict whether each token's alignment error is high or low; when weakly encoded features help predict this difficulty, the auxiliary task encourages their retention.  On BridgeData V2, adding TD and CARE to LeWM reduces average linear- and MLP-probe NMSE for robot-state decoding by 4\% and 18\%, respectively, relative to MotionJEPA, including a 45\% reduction in gripper-state NMSE with an MLP probe. On Colored MNIST and Shapes3D, CARE improves DINOv2's mean attribute-wise linear-probe accuracy by 3.16 and 9.16 percentage points, respectively.
\end{abstract}
    
\section{Introduction}
\label{sec:introduction}

Joint Embedding Predictive Architectures (JEPAs) learn visual representations by predicting learned targets rather than reconstructing pixels~\citep{assran2023self,assran2025vjepa2}. However, low prediction error in learned representation space does not guarantee retention of task-relevant information~\citep{sobal2022jointembeddingpredictivearchitectures}. This limitation manifests as \emph{feature suppression}~\citep{pmlr-v202-xue23d,littwin2024how,enigma2026obsessedencoder}: some factors dominate the representation while other task-relevant features are weakly encoded. Feature suppression can arise from architectural inductive biases~\citep{huh2022the}, a preference for simpler features~\citep{pmlr-v202-xue23d}, and differences in cross-view predictability~\citep{littwin2024how}. In video, a model may learn to predict persistent or slowly varying visual features while failing to encode useful dynamics~\citep{sobal2022jointembeddingpredictivearchitectures}. This can yield low latent prediction error without retaining information needed for downstream tasks. For example, a model trained to predict future representations from dashcam videos might focus on background appearance rather than vehicle motion, limiting its usefulness for driving tasks. In non-temporal data such as unordered images, feature suppression can produce uneven retention of visual attributes. Prior approaches use background-targeted augmentation~\citep{wang2021removing}, action prediction~\citep{zhang2026deltajepa}, or difference-image prediction~\citep{motionjepa2026}. Background-targeted augmentation requires choosing which shortcut to disrupt, while action prediction requires recorded actions. Frame-difference targets can provide a weak learning signal for attributes whose changes are subtle in pixel space ~\citep{motionjepa2026}.

These observations motivate a central question: \emph{what auxiliary supervision can encourage retention of information that latent prediction weakly rewards?} We address this question with a unified self-supervised framework that supplements the backbone training objective with auxiliary classification objectives with supervisory targets derived from temporal proximity in video and alignment difficulty in both images and video. The auxiliary objectives require no additional feature or state annotations.

For video, we introduce \emph{temporal discrimination} (TD) as an auxiliary regularizer to mitigate feature suppression in JEPA training. An auxiliary classifier distinguishes adjacent from temporally distant frame pairs using their representations. Both pair types are drawn from the same video sequence, so sequence identity alone cannot determine the label. TD creates an incentive to retain within-scene variation even when that variation contributes little to latent prediction error. Its supervisory labels depend on frame separation independently of pixel-change magnitude, without requiring action annotations or explicit pixel-difference targets.

For unordered images, we introduce \emph{Corrective Attribute Recovery via Error} (CARE). CARE assigns binary difficulty labels to latent predictions based on their alignment errors and trains an auxiliary classifier to predict these labels. Our \emph{motivating assumption} is that alignment errors can carry information about weakly encoded attributes. Inconsistent encoding across views may produce residual errors associated with these attributes, whereas reliably encoded and predictable attributes tend to contribute less to alignment error. When this association provides information beyond already well-represented features, difficulty prediction can encourage additional attribute retention.

Our experiments assess both attribute retention and the contributions of the two signals. On BridgeData V2, adding TD and CARE to LeWM yields average linear- and MLP-probe NMSE of $0.532$ and $0.292$ on frozen representations. These errors are 34\% and 39\% lower than LeWM's, and 4\% and 18\% lower than MotionJEPA's, respectively. On unordered images, CARE improves DINOv2's mean attribute-wise linear-probe accuracy by $3.16$ percentage points on Colored MNIST and $9.16$ points on Shapes3D. Together, these findings support auxiliary supervision as a practical way to mitigate feature suppression, with benefits that depend on the available signal.

Our main contributions are as follows:
\begin{itemize}
    \item \textbf{Auxiliary self-supervision for feature retention.} We augment the JEPA objective with auxiliary classification, deriving supervision from temporal separation in video and alignment difficulty in both images and video without additional feature or state annotations.
    \item \textbf{Temporal discrimination for video.} We introduce TD, which distinguishes adjacent from distant frame pairs within the same video sequence to encourage retention of dynamic information. TD operates in latent space and derives its labels solely from frame indices, without action annotations.
    \item \textbf{Error-derived supervision without temporal structure.} We introduce CARE, which constructs binary difficulty labels from alignment errors and trains an auxiliary classifier to predict them, and we empirically test the assumption that alignment error reflects weakly encoded features.
\end{itemize}

\begin{figure*}[t]
  \centering
  \includegraphics[width=\textwidth]{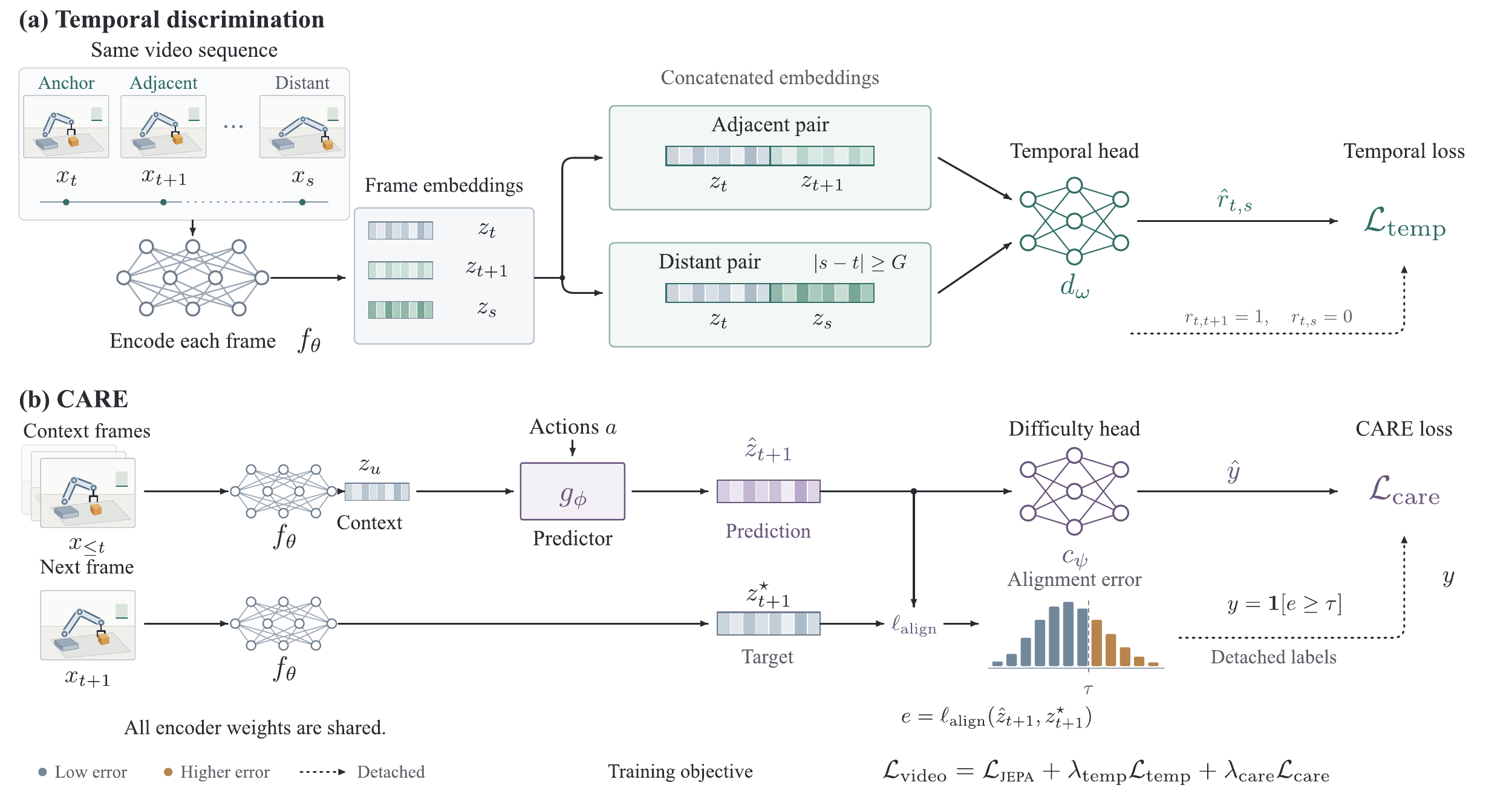}
  \caption{\textbf{Auxiliary self-supervision for feature retention.}
  Context and next-frame embeddings are computed separately with shared
  encoder weights.
  \textbf{(a) Temporal discrimination (TD)} classifies concatenated frame
  embeddings as adjacent or distant within the same video sequence.
  \textbf{(b) CARE} predicts binary alignment-difficulty labels from latent
  predictions. Its targets are obtained by thresholding next-frame alignment
  errors and are detached during optimization. Both auxiliary losses
  supplement the backbone objective and update the shared encoder.
  Pooled frame embeddings are shown.
  For unordered images, CARE derives
  its targets from cross-view alignment errors.}
  \label{fig:care_temporal_combined}
\end{figure*}

\section{Related Work}
\label{sec:Related Works}

\myparagraph{Feature suppression in representation learning.}
Feature suppression has been studied in both contrastive and non-contrastive
representation learning, where training objectives can favor some features
while leaving other task-relevant information weakly encoded
\citep{pmlr-v202-xue23d,littwin2024how,enigma2026obsessedencoder}.
\citet{chen2021intriguing} showed that contrastive learning can prioritize
some features while suppressing others.
\citet{pmlr-v202-xue23d} theoretically analyzed the roles of embedding
capacity and data augmentation, showing that increasing embedding width
alone need not eliminate suppression when augmentations preserve easy
features. In non-contrastive video learning,
\citet{sobal2022jointembeddingpredictivearchitectures} demonstrated that
joint embedding models can encode temporally stationary distractors while
ignoring dynamic information in controlled settings. Avoiding complete
collapse is therefore insufficient: representations can vary across inputs
while retaining only a subset of useful factors. Our framework
supplements the backbone's existing regularization with auxiliary tasks
that encourage feature retention, evaluated through attribute-wise probes.

\myparagraph{Temporal supervision for dynamic representations.}
Temporal supervision can encourage representations to retain information
that a predictive objective overlooks. Background Erasing
\citep{wang2021removing} targets reliance on static backgrounds through
an explicit intervention on training videos.
Inverse dynamics provides action-based supervision for learning dynamic
representations. Sensorimotor
World Models (SMWM) \citep{ivashkov2026sensorimotor} predict the executed
action from consecutive frame embeddings, encouraging action-relevant
representations. Delta-JEPA \citep{zhang2026deltajepa} predicts actions from
the difference between consecutive embeddings, directly supervising latent
displacements. These auxiliary objectives require recorded actions, whereas
our temporal auxiliary labels require only frame indices.

Visual differences provide another source of temporal supervision.
Temporal Difference in Vision (TDV) \citep{daithankar2026tdv} encodes RGB
frame differences, conditioned on the current frame representation, into
a latent change that is added to the current embedding to predict the next.
MotionJEPA \citep{motionjepa2026} uses DISReg to predict embeddings of
difference images from consecutive frame embeddings, supplying auxiliary
targets without action or state labels, and complements this dynamic
objective with a static representation term. Attributes that change infrequently may receive limited
supervision from successive-frame differences. Our temporal discrimination
task distinguishes adjacent from temporally distant frame pairs. TD derives
its classification targets from temporal proximity, independently of
pixel-change magnitude, and can compare frames beyond consecutive timesteps.
Sampling both pair types within the same
video sequence reduces the usefulness of scene identity as a shortcut.
Our auxiliary labels require only frame indices, although recorded actions
still condition our video predictor (\cref{sec:video_feature_suppression}).

\myparagraph{Auxiliary supervision without temporal structure.}
For unordered images, temporal relationships cannot supply auxiliary
labels. Existing interventions instead modify the training views or
introduce additional prediction targets. Selective augmentations can mitigate feature suppression
\citep{chen2021intriguing}, but their design must account for which information
the transformations preserve or disrupt. Predictive Contrastive Learning
(PCL) \citep{10030871} augments contrastive learning with input-reconstruction
objectives, providing an additional incentive to retain information about
the observations. \citet{yu2025why} analyze JEPA models trained jointly
with an auxiliary regression task. Under deterministic dynamics and zero-loss
assumptions, they show that observations distinguished by transition dynamics
or auxiliary labels must retain distinct representations. Our work investigates
how to construct auxiliary classification targets from temporal proximity and
alignment errors without additional annotations. CARE predicts error-derived difficulty labels from latent predictions,
providing auxiliary supervision without reconstructing inputs or requiring
feature annotations
(\cref{sec:image_feature_suppression}).

\section{Method}
\label{sec:methodology}
We first define the learning setup and motivate auxiliary supervision for
feature retention. We then introduce temporal discrimination for video and
CARE, which predicts alignment difficulty without requiring temporal
structure. Finally, we combine both objectives for video training
(\cref{fig:care_temporal_combined}).

\subsection{Setup and Motivation}
\label{sec:setup_motivation}
We consider a data distribution $\mathcal{D}$. Each sample provides a context
$u$, a target $v$, and optional action information $a$. In video, the context
comprises a frame history, the target is the next frame, and $a$ denotes the
corresponding recorded action sequence. For unordered images, augmentations
produce context and target views through masking, cropping, or photometric
augmentation, and $a=\varnothing$. We use $\mathcal{T}$ to denote the sampling
procedure for $(u,v,a)$ in either setting.
Let $z_u=f_\theta(u)$ be the context representation and
$\hat z_v=g_\phi(z_u,a)$ the predicted target representation aligned with
$z_v^\star$. The encoder $f_\theta$ includes any projection head.
For backbones without a separate predictor, such as
DINOv2~\citep{oquab2024dinov} and
LeJEPA~\citep{balestriero2025lejepaprovablescalableselfsupervised}, we set
$g_\phi(z_u,\varnothing)=z_u$. Let $P_v$ denote the number of target alignment
tokens, with $p\in\{1,\ldots,P_v\}$ indexing these tokens. These are target
patch tokens for patch-based models, or a single pooled view or frame
embedding ($P_v=1$).

The target construction and gradient flow follow the backbone. In
teacher--student variants, the target is constructed from
$\mathrm{sg}(f_{\bar\theta}(v))$, where $\mathrm{sg}$ denotes stop-gradient
and $\bar\theta$ is updated by an exponential moving average of $\theta$.
Any normalization or target processing follows the original backbone.
Shared-encoder variants instead use differentiable targets from $f_\theta$.
The auxiliary objectives preserve these target constructions and gradient
paths. They add supervision to the online representations by classifying
temporal proximity or alignment difficulty.

For I-JEPA and DINOv2, $\hat z_{v,p}$ denotes the online branch's output
for token $p$, and $z^\star_{v,p}$ is the corresponding processed
teacher target. For LeWM, $\hat z_v$ is the next-frame embedding
predicted from the frame history and recorded actions, and $z_v^\star$ is
the next-frame embedding produced by the shared encoder.

At iteration $k\in\{1,\ldots,K\}$, the alignment error for token
$p$ is
\begin{equation}
\label{eq:patch_energy}
e_{k,p}=\ell_{\mathrm{align}}(\hat z_{v,p},z^\star_{v,p}),
\end{equation}
where $\ell_{\mathrm{align}}$ denotes the backbone-specific alignment loss,
including any normalization and target processing.
For LeWM, this is the mean squared error over embedding
coordinates.
The alignment objective is
\begin{equation}
\mathcal{L}_{\mathrm{align}}
=\mathbb{E}_{\substack{x\sim\mathcal{D}\\(u,v,a)\sim\mathcal{T}(x)}}
\left[\frac{1}{P_v}\sum_{p=1}^{P_v}
\ell_{\mathrm{align}}(\hat z_{v,p},z^\star_{v,p})\right].
\label{eq:alignment_loss}
\end{equation}
We write the backbone objective as
\begin{equation}
\mathcal{L}_{\textsc{jepa}}
=\lambda_{\mathrm{align}}\mathcal{L}_{\mathrm{align}}
+\lambda_{\mathrm{reg}}\mathcal{L}_{\mathrm{reg}},
\label{eq:jepa_loss}
\end{equation}
where $\mathcal{L}_{\mathrm{reg}}$ denotes the backbone's explicit representation
regularizer and the weights retain its original loss scaling.

The alignment objective measures agreement between learned representations.
Features weakly encoded in the target can contribute little to this objective,
even when they are predictable from the context. This limitation motivates
auxiliary supervision from temporal separation and alignment difficulty.
Temporal separation requires video; alignment difficulty also applies to images.

\subsection{Temporal Discrimination}
\label{sec:video_feature_suppression}
In video, temporal persistence can reinforce feature suppression: static
factors remain predictive across successive frames, allowing the model to
achieve low alignment error while underrepresenting changes in scene
state~\citep{sobal2022jointembeddingpredictivearchitectures}. Temporal
separation provides auxiliary supervision independent of the current
alignment errors. We use it to distinguish adjacent from distant frame
pairs within the same video sequence, encouraging the encoder to retain
within-scene variation.

Given a video sequence of frames $\{x_t\}_{t=1}^{T}$, let
$z_t=f_\theta(x_t)$ denote the frame representation. For each anchor $x_t$,
we form an adjacent pair $(x_t,x_{t+1})$ and sample a distant frame $x_s$
uniformly from the same video sequence subject to $|s-t|\geq G$, where $G>1$
is the minimum temporal separation. The sampled pairs receive binary labels
\begin{equation}
r_{t,s}=
\begin{cases}
1, & s=t+1 \quad \text{(adjacent)},\\
0, & |s-t|\geq G \quad \text{(distant)}.
\end{cases}
\label{eq:temporal_pair_labels}
\end{equation}
Sampling distant pairs from different video sequences could allow the
classifier to exploit sequence-specific cues, such as background
appearance, instead of temporal changes. We therefore sample both
adjacent and distant pairs within the same video sequence, so sequence
identity alone cannot distinguish the two classes.

An auxiliary classifier predicts these labels from concatenated frame
representations:
\begin{equation}
\begin{aligned}
\hat r_{t,s}&=\sigma\!\left(d_\omega([z_t;z_s])\right),\\
\mathcal L_{\mathrm{temp}}
&=\mathbb E_{(x_t,x_s)\sim\mathcal P}
\left[\mathrm{BCE}(\hat r_{t,s},r_{t,s})\right],
\end{aligned}
\label{eq:video_temporal_discrimination}
\end{equation}
where $[z_t;z_s]$ denotes the concatenated frame representations. The
sampling distribution $\mathcal P$ draws pairs from within training
video sequences, assigning equal probability to the adjacent and distant classes.

Temporal discrimination supplements the backbone objective:
\begin{equation}
\mathcal L_{\mathrm{TD}}
=\mathcal L_{\textsc{jepa}}
+\lambda_{\mathrm{temp}}\mathcal L_{\mathrm{temp}}.
\label{eq:td_total_loss}
\end{equation}
The temporal task introduces two hyperparameters: the minimum temporal
separation $G$ and the auxiliary-loss weight $\lambda_{\mathrm{temp}}$.
Its labels depend only on frame indices,
while gradients through both frame representations update the encoder.
If all frames in a video sequence have identical representations, the classifier
receives identical inputs for both pair types and cannot distinguish their
labels. This objective therefore encourages distinctions within each video sequence
without requiring feature or state annotations. However, TD requires temporal structure and cannot be applied directly to
non-temporal data, such as unordered image collections.

\subsection{CARE: Supervision without Temporal Structure}
\label{sec:image_feature_suppression}
Unordered images lack the temporal structure needed to construct temporal
labels, but alignment errors between augmented views provide an alternative
source of supervision. We use these errors to define Corrective Attribute
Recovery via Error (CARE), an auxiliary task that predicts alignment
difficulty from latent predictions.

CARE is motivated by the assumption that residual alignment errors can
carry information about weakly encoded attributes.
\emph{Intuitively, reliably encoded
attributes that are predictable across views can be aligned accurately,
contributing little to the residual error. In contrast, attributes whose
encoding remains incomplete or inconsistent may be harder to predict or align,
resulting in higher alignment errors.}
We formalize this motivating error--feature correlation
in Assumption~\ref{assump:error-attribute}.
Alignment difficulty
may therefore serve as an indirect signal of insufficient attribute encoding.
CARE trains an auxiliary classifier to distinguish low and high-error tokens.
By making prediction difficulty an auxiliary target, CARE favors
representations that retain information useful for distinguishing these
tokens. When weakly represented attributes inform the binary difficulty
labels beyond already well-represented features, this inductive bias
encourages the representation to retain additional information about
those attributes.
This incentive is conditional: difficulty may also be predictable from
nuisance factors or existing features, and therefore does not guarantee
attribute recovery.

\begin{assumption}[Selective error informativeness]
\label{assump:error-attribute}
Let $\{w_j\}_{j=1}^m\subset\mathbb{S}^{d-1}$ denote candidate feature
directions, with coordinates
\[
a_j(x)\mathrel{:=}\langle z_\theta(x),w_j\rangle.
\]
Let $\mathcal{M}\subseteq\{1,\ldots,m\}$ index suppressed directions
and $\mathcal{K}\mathrel{:=}\{1,\ldots,m\}\setminus\mathcal{M}$ the
remaining, well-represented directions.

Let $e_{p}(x)$ denote the token-wise alignment error induced by sampling
$x\sim\mathcal{D}$, $(u,v,a)\sim\mathcal{T}(x)$, and
$p\sim\mathrm{Unif}(\{1,\ldots,P_v\})$:
\[
e_p(x)\mathrel{:=}\ell_{\mathrm{align}}(\hat z_{v,p},z^\star_{v,p}).
\]
There exist constants $0\leq\delta<\gamma\leq1$ such that
\begin{align}
\bigl|\operatorname{Corr}(e_p(x),a_j(x))\bigr|
&\geq\gamma && (\exists\,j\in\mathcal{M}),
\label{eq:error-aligns-degenerate}\\
\bigl|\operatorname{Corr}(e_p(x),a_j(x))\bigr|
&\leq\delta && (\forall\,j\in\mathcal{K}).
\label{eq:error-uncorrelated-covered}
\end{align}
\end{assumption}

Assumption~\ref{assump:error-attribute} states that alignment error is
informative about at least one suppressed feature direction while being
less strongly correlated with well-represented directions. This
motivates using error-derived labels as auxiliary supervision, but does not
by itself establish that predicting the binary labels requires suppressed
features or guarantee their recovery.
We validate this assumption empirically in \cref{sec:error_feature_analysis}.

Motivated by this assumption, CARE augments JEPA training with a quantile-based
threshold that partitions token-wise alignment errors into easy and hard
examples, and an auxiliary binary classifier that predicts these labels from
latent predictions.

We define binary difficulty labels by
\begin{equation}
\tau_k=Q_{1-\rho}(\mathcal E_k),\qquad
y_{k,p}=\mathbf{1}[e_{k,p}\geq\tau_k],
\label{eq:energy_partition}
\end{equation}
where $\mathcal E_k$ denotes the collection of token-wise alignment errors
at iteration $k$, and $\rho$ is the desired proportion of hard predictions.
Here, $Q_{1-\rho}$ denotes the empirical
$(1-\rho)$-quantile. Quantile thresholding defines difficulty relative to
the current error distribution, adapting the classification boundary as the
scale of alignment errors changes.

The resulting binary label $y_{k,p}$ provides a self-supervised target for an
auxiliary classifier $c_\psi$, trained to classify alignment difficulty from
the predicted target representation:
\begin{equation}
\label{eq:aux-clf-loss}
\begin{gathered}
\hat y_{k,p}
= \sigma\!\left(c_\psi(\hat z_{v,p})\right), \\
\mathcal{L}^k_{\mathrm{care}}
=
\mathbb{E}_{\substack{x\sim\mathcal{D}\\(u,v,a)\sim\mathcal{T}(x)}}\left[
\frac{1}{P_v}
\sum_{p=1}^{P_v}
\mathrm{BCE}\big(\hat y_{k,p},y_{k,p}\big)
\right].
\end{gathered}
\end{equation}

When temporal supervision is unavailable, the training objective is
\begin{equation}
\mathcal{L}^{k}
=
\mathcal{L}_{\textsc{jepa}}^{k}
+
\lambda_{\mathrm{care}}\mathcal{L}_{\mathrm{care}}^{k},
\label{eq:total_loss}
\end{equation}
This formulation introduces two hyperparameters: $\rho$, the desired
proportion of hard predictions, and $\lambda_{\mathrm{care}}$, the weight of
the auxiliary loss. The backbone objective $\mathcal{L}_{\textsc{jepa}}$
retains the regularization in Eq.~\eqref{eq:jepa_loss}.
The difficulty labels are detached and remain fixed during each gradient
update, while gradients from the auxiliary classifier propagate through its
input to the online representation network. The backbone's original gradient
paths are preserved.
The auxiliary task encourages representations that distinguish alignment
difficulty; its usefulness for under-represented features depends
on the information carried by the error-derived labels. CARE requires no
additional annotations.

\myparagraph{Joint training.}
For video, we combine TD with CARE applied to next-frame prediction errors
(\cref{fig:care_temporal_combined}). In LeWM, CARE derives detached
difficulty labels from pooled-embedding errors ($P_v=1$) using
Eq.~\eqref{eq:energy_partition} and predicts them from $\hat z_v$.
Both auxiliary losses update the shared encoder through the joint objective:
\begin{equation}
\begin{aligned}
\mathcal L_{\mathrm{video}}={}&\mathcal L_{\textsc{jepa}}
+\lambda_{\mathrm{temp}}\mathcal L_{\mathrm{temp}}\\
&+\lambda_{\mathrm{care}}\mathcal L_{\mathrm{care}}.
\end{aligned}
\label{eq:video_total_loss}
\end{equation}
TD encourages temporal distinctions even when state changes contribute
little to alignment error, while CARE exploits residual difficulty when
it is informative about weakly encoded attributes. Their individual and joint
contributions are evaluated in \cref{sec:ablation_analysis}.

\section{Experiments}
\label{sec:experiments}

\begin{table*}[!t]
\centering
\footnotesize
\setlength{\tabcolsep}{4pt}
\renewcommand{\arraystretch}{1.1}
\caption{\textbf{Robot-state decoding on real-world robot data (BridgeData V2).}
We evaluate linear and residual MLP probes trained on frozen encoder
embeddings, reporting normalized mean squared error (NMSE) for position,
orientation, and gripper state. Avg denotes the mean across these three
attributes; lower values indicate better performance. Our method augments
LeWM with temporal discrimination and CARE, with results averaged over three
training runs. Best and second-best results are shown in bold and
underlined, respectively.}
\label{tab:bridgedata_probing}
\begin{tabular*}{\textwidth}{@{\extracolsep{\fill}}l*{8}{c}@{}}
\toprule
& \multicolumn{4}{c}{Offline Residual MLP Probe NMSE$\downarrow$}
& \multicolumn{4}{c}{Offline Linear Probe NMSE$\downarrow$} \\
\cmidrule(lr){2-5}\cmidrule(lr){6-9}
Method & Avg & Position & Orientation & Gripper
& Avg & Position & Orientation & Gripper \\
\midrule
LeWM & 0.480 & 0.304 & 0.523 & 0.871
& 0.805 & 0.662 & 0.896 & 0.968 \\
LeWM-Flat & 0.517 & 0.258 & 0.661 & 0.877
& 0.782 & 0.601 & 0.904 & 0.978 \\
MotionJEPA & \underline{0.354} & \underline{0.086} & \underline{0.490} & \underline{0.764}
& \underline{0.556} & \textbf{0.213} & \textbf{0.786} & \underline{0.923} \\
\midrule
Ours & \textbf{0.292} & \textbf{0.078} & \textbf{0.463} & \textbf{0.422}
& \textbf{0.532} & \underline{0.214} & \underline{0.820} & \textbf{0.620} \\
\bottomrule
\end{tabular*}
\end{table*}

\begin{table*}[t]
\centering
\footnotesize
\setlength{\tabcolsep}{3pt}
\renewcommand{\arraystretch}{0.95}
\setlength{\aboverulesep}{0.3ex}
\setlength{\belowrulesep}{0.4ex}
\captionsetup{skip=3pt}
\caption{\textbf{State decoding on Pong and Dino.}
Residual MLP-probe NMSE ($\downarrow$) on frozen embeddings, averaged over
three runs. Training lengths: 4 frames (Pong), 32 (Dino).
Pong baselines: \citet{motionjepa2026}, Table~1(a); Dino: our reruns with
optimized LeWM/SMWM configurations. Avg aggregates all state dimensions.
Bold/underline mark best/second-best values at three-decimal precision,
including ties.}
\label{tab:games_mlp}
\begin{tabular*}{\textwidth}{@{\extracolsep{\fill}}l*{10}{c}@{}}
\toprule
& \multicolumn{4}{c}{Pong} & \multicolumn{6}{c}{Dino} \\
\cmidrule(lr){2-5}\cmidrule(lr){6-11}
Method & Avg & Ball & Bats & Score & Avg & Cactus & Clouds & Dino & Hearts & Sky \\
\midrule
ForwardOnly & 1.058 & 1.260 & 1.001 & 0.930 & 0.949 & 1.003 & 1.002 & 1.002 & 1.031 & 0.511 \\
Random & 0.116 & 0.143 & 0.093 & 0.115 & 0.361 & 0.833 & 0.535 & 0.116 & 0.031 & \textbf{0.004} \\
SMWM & 0.651 & 0.983 & \textbf{0.002} & 1.003 & 0.582 & 0.253 & 1.008 & \underline{0.004} & 0.635 & 0.114 \\
LeWM & 0.061 & 0.163 & 0.018 & 0.012 & 0.258 & 0.955 & \underline{0.060} & 0.652 & 0.008 & \underline{0.011} \\
LeWM-Time & 0.687 & 0.022 & 0.972 & 1.002 & 0.696 & \textbf{0.006} & 1.004 & \underline{0.004} & 0.963 & 1.004 \\
LeWM-Detached & 0.048 & 0.103 & 0.038 & \underline{0.008} & 0.312 & 0.998 & 0.070 & 0.872 & 0.010 & 0.016 \\
LeWM-Flat & 0.008 & 0.012 & 0.004 & \underline{0.008} & 0.293 & 0.485 & 0.518 & \textbf{0.002} & \underline{0.006} & 0.013 \\
MotionJEPA & \textbf{0.004} & \underline{0.005} & \underline{0.003} & \textbf{0.004} & \textbf{0.022} & \underline{0.009} & \textbf{0.040} & 0.007 & \textbf{0.005} & \textbf{0.004} \\
\midrule
Ours & \underline{0.006} & \textbf{0.004} & \underline{0.003} & 0.011 & \underline{0.043} & 0.018 & 0.081 & \underline{0.004} & 0.009 & 0.013 \\
\bottomrule
\end{tabular*}
\end{table*}

\begin{table*}[t]
\centering
\footnotesize
\setlength{\tabcolsep}{4pt}
\renewcommand{\arraystretch}{1.1}
\caption{\textbf{Attribute-wise linear-probe accuracy} (\%, mean $\pm$ std over five matched random seeds) for DINOv2 with and without CARE. Attributes are: Colored MNIST (\emph{Color}, \emph{Digit}); 3D Shapes (\emph{Shape}, \emph{Scale}, \emph{Orientation}, \emph{Floor Color}). CARE improves weaker attributes while preserving strong performance on easier ones. Best results are in bold.}
\label{tab:results_dinov2}
\begin{tabular*}{\textwidth}{@{\extracolsep{\fill}}llcccccc@{}}
\toprule
Dataset & Method & Attr. A & Attr. B & Attr. C & Attr. D & Avg & $\Delta$ Avg \\
\midrule
Colored MNIST
& DINOv2    & 98.32 $\pm$ 0.26 & 80.78 $\pm$ 1.36 & -- & -- & 89.55 $\pm$ 0.69 & -- \\
& DINOv2 + CARE & 98.23 $\pm$ 0.16 & \textbf{87.18 $\pm$ 1.15} & -- & -- & \textbf{92.71 $\pm$ 0.58} & \textbf{+3.16} \\
\midrule
3D Shapes
& DINOv2    & 88.65 $\pm$ 0.56 & 67.96 $\pm$ 0.99 & 87.20 $\pm$ 2.53 & 99.89 $\pm$ 0.04 & 85.93 $\pm$ 0.46 & -- \\
& DINOv2 + CARE & \textbf{97.25 $\pm$ 0.53} & \textbf{90.48 $\pm$ 1.50} & \textbf{92.65 $\pm$ 1.95} & \textbf{99.98 $\pm$ 0.01} & \textbf{95.09 $\pm$ 0.42} & \textbf{+9.16} \\
\bottomrule
\end{tabular*}
\end{table*}

\begin{table*}[!t]
\centering
\footnotesize
\setlength{\tabcolsep}{4pt}
\renewcommand{\arraystretch}{1.1}
\caption{\textbf{Frozen-backbone linear evaluation after ImageNet-1K pretraining.}
Accuracy (\%) using VISSL. The baseline is I-JEPA+StoP \citep{bar2024stop};
$\Delta$ denotes the change with CARE in percentage points.
Best results for each dataset are bold.}
\label{tab:stop_transfer}
\begin{tabular*}{\textwidth}{@{\extracolsep{\fill}}l*{9}{r}@{}}
\toprule
Method & DTD & Aircraft & Cars & CIFAR-10 & CIFAR-100 & Flowers & Food & Pets & ImageNet-1K \\
\midrule
I-JEPA+StoP & 73.99 & \textbf{51.55} & \textbf{57.24} & 97.33 & 86.49 & \textbf{94.11} & 81.69 & 93.08 & 77.69 \\
+ CARE & \textbf{74.04} & 50.47 & 57.19 & \textbf{97.50} & \textbf{86.85} & 92.99 & \textbf{83.25} & \textbf{93.30} & \textbf{78.36} \\
\midrule
$\Delta$ & $+0.05$ & $-1.08$ & $-0.05$ & $+0.17$ & $+0.36$ & $-1.12$ & $+1.56$ & $+0.22$ & $+0.67$ \\
\bottomrule
\end{tabular*}
\end{table*}

We evaluate TD and CARE on image and video benchmarks,
comparing them with prior methods using frozen encoders. Attribute probes
measure which scene and object properties remain decodable, while
recognition and transfer experiments assess downstream performance. We
ablate both objectives to isolate their individual and combined
contributions. Finally, we examine correlations between alignment errors and
weakly represented attributes to test the assumption motivating CARE.

\subsection{Experimental Setup}
\label{sec:experimental_setup}
\myparagraph{Datasets:}
We evaluate the proposed approach across synthetic and real-world domains
using two game environments, Pong and Dino
\citep{motionjepa2026}; a robot manipulation dataset,
BridgeData V2 \citep{walke2023bridgedata}; and two image attribute
benchmarks, Colored MNIST \citep{Kim_2019_CVPR} and
Shapes3D \citep{3dshapes18}.
Both game benchmarks originally use four-frame sequences. We keep this
setting for Pong and adapt Dino to 32-frame sequences, so that the
evaluation covers both short and long temporal contexts.
In Pong, we evaluate the retention of ball, bat, and scoreboard state,
while in Dino, we assess cactus, cloud, dinosaur, heart, and sky features.
BridgeData V2 contains real-world manipulation video sequences, enabling
evaluation of position, orientation, and gripper state amid persistent
scene appearance. For Colored MNIST, we construct a deconfounded variant
in which digit identity and color are independent, each taking ten values.
Shapes3D provides controllable generative factors; we evaluate shape,
scale, orientation, and floor color. These image benchmarks assess
attribute retention without temporal supervision.
Additionally, we pretrain on ImageNet-1K \citep{5206848} and
evaluate recognition on ImageNet-1K and transfer to eight datasets:
DTD, Aircraft, Cars, CIFAR-10, CIFAR-100, Flowers, Food, and Pets.

\myparagraph{Baselines:}
Following~\citep{motionjepa2026}, we compare the proposed approach with
the following methods:
LeWM and its LeWM-Flat, LeWM-Time, and LeWM-Detached variants,
SMWM \citep{ivashkov2026sensorimotor}, and MotionJEPA
\citep{motionjepa2026}.
ForwardOnly trains solely with the forward prediction loss, predicting
the next image embedding from previous embeddings and actions, without
an additional mechanism to prevent representation collapse. Random uses
fixed, randomly initialized weights without training the world model,
measuring the information present in its embeddings before learning.
Among these methods, SMWM uses inverse dynamics supervision, while
MotionJEPA derives auxiliary targets from frame differences. We apply
TD and CARE to LeWM to assess their benefits over the backbone objective.
For unordered images, we compare CARE with the corresponding DINOv2
\citep{oquab2024dinov} and I-JEPA \citep{assran2023self} backbones.
For ImageNet-1K pretraining and transfer, we use I-JEPA with stochastic
positional embeddings (StoP) \citep{bar2024stop} as the baseline.

\myparagraph{Evaluation Protocol:}
We assess feature retention by training probes on encoder embeddings while
keeping the encoder fixed, following the video evaluation approach of
\citet{motionjepa2026}. Our primary video metric is normalized mean squared
error (NMSE), with lower values indicating better recovery of game and
robot state attributes. Linear and residual MLP probes assess linear and
nonlinear decodability, respectively. We report attribute-wise errors and
their aggregate to reveal differences in feature retention. For unordered
image benchmarks, we report linear-probe accuracy separately for each
attribute and averaged across attributes. For ImageNet-1K and transfer
datasets, we report classification accuracy using linear probes trained
with VISSL \citep{goyal2021vissl}.

The main BridgeData V2 comparison evaluates TD+CARE and reports means
across five training runs. Image attribute experiments use three matched
random seeds for the baseline and CARE, with results reported as means
and standard deviations. ImageNet-1K experiments use fewer seeds because
of computational constraints, with seeds matched between I-JEPA+StoP and
I-JEPA+StoP+CARE.
For Pong, we report the three-run baseline averages from
Tables~1(a) and~5(a) of \citet{motionjepa2026}, including variants selected
by hyperparameter search. For Dino, we rerun the baselines.

Implementation details are provided in Appendix~C.

\subsection{Results}
\label{sec:evaluation_results}
\label{sec:video_results}

We compare the proposed approach with the baselines described in
\cref{sec:experimental_setup}.
\Cref{tab:bridgedata_probing,tab:results_dinov2,tab:stop_transfer} report
state decoding, image attribute retention, and recognition accuracy,
respectively. These evaluations examine whether auxiliary supervision
improves the information retained by the learned representations.
\Cref{tab:games_mlp} reports game-state decoding. Linear-probe and
predicted-rollout results appear in Appendices~A and~B, respectively.

\begin{table*}[!t]
\centering
\footnotesize
\caption{\textbf{Attribute-wise component ablation on BridgeData V2.}
Frozen linear and MLP-probe validation NMSE ($\downarrow$) for one matched
training seed. All variants use LeWM; $\checkmark$ and -- indicate
enabled and disabled loss components, respectively. Evaluation clips are sampled from the training video
sequences. State averages weight position, orientation, and gripper groups
3:3:1. Lowest values at three-decimal precision are bold, including ties;
no uncertainty estimates are available.}
\label{tab:component_ablation}
\setlength{\tabcolsep}{4pt}
\renewcommand{\arraystretch}{1.1}
\begin{tabular*}{\textwidth}{@{\extracolsep{\fill}}ccc*{8}{c}@{}}
\toprule
\multicolumn{3}{c}{Loss components}
& \multicolumn{4}{c}{Frozen Linear Probe NMSE$\downarrow$}
& \multicolumn{4}{c}{Frozen MLP Probe NMSE$\downarrow$} \\
\cmidrule(lr){1-3}\cmidrule(lr){4-7}\cmidrule(lr){8-11}
$\mathcal L_{\textsc{jepa}}$ & $\mathcal L_{\mathrm{temp}}$ & $\mathcal L_{\mathrm{care}}$
& Position & Orientation & Gripper & Avg
& Position & Orientation & Gripper & Avg \\
\midrule
$\checkmark$ & -- & -- & 0.592 & 0.856 & 0.939 & 0.755
& 0.310 & 0.603 & 0.862 & 0.515 \\
$\checkmark$ & $\checkmark$ & -- & 0.203 & 0.822 & \textbf{0.678} & 0.536
& 0.082 & \textbf{0.516} & \textbf{0.495} & \textbf{0.327} \\
$\checkmark$ & -- & $\checkmark$ & 0.473 & 0.852 & 0.937 & 0.702
& 0.208 & 0.572 & 0.835 & 0.454 \\
$\checkmark$ & $\checkmark$ & $\checkmark$ & \textbf{0.188} & \textbf{0.814} & 0.680 & \textbf{0.527}
& \textbf{0.079} & 0.518 & 0.497 & \textbf{0.327} \\
\bottomrule
\end{tabular*}
\end{table*}

\myparagraph{Video state decoding.}
As shown in \cref{tab:bridgedata_probing}, combining TD and CARE with
LeWM yields lower average NMSE than all listed baselines with both probe
types. Average linear-probe NMSE decreases from 0.805 for LeWM to 0.532,
while MLP-probe NMSE decreases from 0.480 to 0.292. Compared with
MotionJEPA, the corresponding errors decrease from 0.556 to 0.532 and
from 0.354 to 0.292, respectively.

The largest advantage over MotionJEPA occurs in gripper decoding:
MLP-probe NMSE decreases from 0.764 to 0.422, while linear-probe NMSE
decreases from 0.923 to 0.620. Position and orientation decoding improve
with the MLP probe, while MotionJEPA retains lower errors for these
attributes with the linear probe.

\myparagraph{Image attribute retention.}
\label{sec:image_results}
\Cref{tab:results_dinov2} evaluates CARE without temporal supervision.
Adding CARE to DINOv2 increases mean attribute-wise accuracy from 89.55\%
to 92.71\% on Colored MNIST and from 85.93\% to 95.09\% on Shapes3D,
gains of 3.16 and 9.16 percentage points, respectively. On Colored MNIST,
digit accuracy improves from 80.78\% to 87.18\%, while color accuracy
remains close to its already high baseline level (98.32\% versus 98.23\%).
The improvement therefore comes from the more weakly encoded digit
attribute.

On Shapes3D, CARE improves all four evaluated attributes. The largest gain
is in scale, where accuracy increases from 67.96\% to 90.48\%, followed
by shape (88.65\% to 97.25\%) and orientation (87.20\% to 92.65\%).
Floor color remains near saturation. The larger gains on initially weaker
attributes are consistent with CARE's motivation of encouraging retention
of information that the backbone objective weakly rewards.

\myparagraph{ImageNet pretraining and transfer.}
\Cref{tab:stop_transfer} examines recognition performance beyond the
attribute benchmarks. Adding CARE to I-JEPA+StoP increases ImageNet-1K
linear-probe accuracy from 77.69\% to 78.36\%. CARE also improves five of
the eight transfer datasets, with the largest gain on Food (1.56 percentage
points). Aircraft and Flowers decrease by 1.08 and 1.12 points,
respectively, while Cars changes by $-0.05$ points. These results indicate
that error-derived supervision can benefit downstream recognition,
although its effects vary across tasks.

\subsection{Ablation Studies}
\label{sec:ablation_analysis}
We perform ablation studies to evaluate the contributions of the two
auxiliary objectives on BridgeData V2. We selectively enable TD and CARE
to examine their individual and joint effects on state decoding with
linear and residual MLP probes. Additionally, we examine attribute variation within each video sequence
to investigate the benefit of temporal supervision. The component ablation uses the same
backbone objective, training budget, and probe protocol across variants,
with one matched training seed. Training and probe settings are detailed
in Appendix~C.1.

\begin{table}[!t]
\centering
\caption{Mean absolute pixel change between consecutive frames on BridgeData~V2,
relative to static frames (3{,}000 sampled steps per group). Gripper motion is
barely distinguishable from static frames, whereas changes in end-effector
position are clearly visible.}
\label{tab:pixel_change}
\footnotesize
\setlength{\tabcolsep}{3pt}
\begin{tabular*}{\columnwidth}{@{\extracolsep{\fill}}lcc@{}}
\toprule
Step type & Pixel change & Rel.\ to static \\
\midrule
Position and gripper static       & 0.011 & 1.00$\times$ \\
Gripper changes, position static  & 0.014 & 1.26$\times$ \\
Position changes, gripper static  & 0.038 & 3.48$\times$ \\
\bottomrule
\end{tabular*}
\end{table}

\myparagraph{Effect of loss components:}
We compare the backbone objective alone with variants that add CARE, TD,
or both, as summarized in \cref{tab:component_ablation}. Without either
auxiliary loss, LeWM obtains average linear and MLP-probe NMSE of 0.755
and 0.515, respectively. Adding CARE reduces these errors to 0.702 and
0.454, with its largest attribute-wise gains in position decoding:
position NMSE decreases from 0.592 to 0.473 (20\%) with the linear probe
and from 0.310 to 0.208 (33\%) with the MLP probe.
Adding TD yields larger reductions, reaching 0.536 and 0.327, and
substantially improves both position and gripper decoding. Combining CARE and TD further reduces average linear-probe NMSE to 0.527,
while average MLP-probe NMSE remains at 0.327. Position error decreases
from 0.203 to 0.188 with the linear probe and from 0.082 to 0.079 with the
MLP probe. However, gripper error increases slightly with both probes,
and MLP orientation error also increases. CARE therefore provides
additional position information beyond TD, with benefits that vary across
attributes. 

\myparagraph{Temporal discrimination versus frame-difference supervision.}
To investigate the gains from temporal discrimination (TD) over MotionJEPA, we analyse the temporal and pixel-space changes associated with two attributes end-effector position and gripper state for which the methods show different degrees of improvement (\cref{tab:pixel_change}). Gripper state changes gradually: an open–close transition spans approximately five frames, with a single-step change accounting for only 4\% of its within-sequence variance, compared with 41\% over four steps. These transitions are also subtle in pixel space. When only the gripper moves, consecutive-frame pixel change is $1.26\times$ that of static frames, compared with $3.48\times$ when only the arm moves. Objectives based on consecutive-frame differences in pixel space, such as the dynamic term of DISReg in MotionJEPA~\citep{motionjepa2026}, may therefore provide a weak learning signal for gripper motion. This interpretation is consistent with MotionJEPA's low MLP-probe NMSE for end-effector position (0.086) but substantially higher error for gripper state (0.764; \cref{tab:bridgedata_probing}). In contrast, TD derives supervision from frame indices and operates on latent representations, without directly tying its learning signal to the magnitude of consecutive-frame pixel changes. These observations suggest that TD can provide more effective supervision for attributes that change gradually or induce subtle visual changes, such as gripper state.

\begin{figure}[t]
    \centering
    \includegraphics[width=\linewidth]{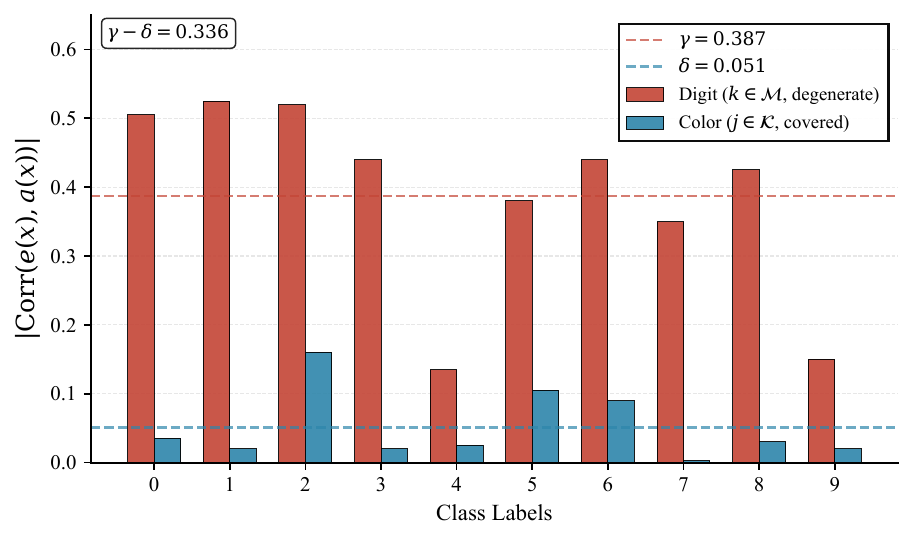}
    \caption{\textbf{Selective error--feature correlation on Colored MNIST.}
    Absolute Pearson correlations between alignment error and I-JEPA
    representation projections onto class-specific linear-probe directions.
    Correlations are consistently higher for suppressed digit features than
    for well-represented colour features. Dashed lines mark group means
    (digit: 0.387; colour: 0.051).}
    \label{fig:validating_assumption}
\end{figure}

\subsection{Alignment Error as a Signal of Feature Suppression}
\label{sec:error_feature_analysis}
We test Assumption~\ref{assump:error-attribute} on a Colored-MNIST\citep{Kim_2019_CVPR}
dataset using I-JEPA representations. Each image has two independent
features, digit identity and colour, each with 10 values. Linear probes
show that colour is strongly encoded (96\% accuracy) while digit identity is weakly
encoded(60\% accuracy), so we treat digit directions as suppressed ($\mathcal{M}$) and
colour directions as well represented ($\mathcal{K}$). For each feature
value, we use the corresponding linear-probe weight vector as $w_j$ and
compute the absolute Pearson correlation between the alignment error $e(x)$
and the projection $a_j(x)=\langle z_\theta(x),w_j\rangle$.
As shown in \cref{fig:validating_assumption}, for every class the digit
direction correlates more strongly with alignment error than the colour
direction, with mean absolute correlations of 0.387 and 0.051,
respectively. These results support Assumption~\ref{assump:error-attribute}:
alignment error is selectively informative about suppressed features.

\section{Conclusion}
\label{sec:conclusion}

We introduced a self-supervised regularisation framework for feature
retention in latent prediction. For video, temporal discrimination uses frame
separation within each video sequence to encourage sensitivity to changes
in scene state. When temporal structure is unavailable, CARE supplies
auxiliary supervision by classifying alignment difficulty. CARE can also
be added to temporal discrimination in video. Robot-state probes evaluate
the video representations and the contributions of both objectives, while
image experiments show improved decodability of several attributes
weakly encoded by the baseline representations.
\par

\clearpage
\section*{LLM Usage Statement}
Large language models (LLMs), specifically Claude and ChatGPT, were used
to assist in preparing and polishing the manuscript and associated research
materials. Their use included refining language, improving readability and
clarity, rephrasing sentences, checking grammar, and improving the flow of
the text. These tools also assisted with creating and refining figures,
developing and revising code, and summarizing related work for the
literature review.

The authors take full responsibility for the research methodology,
experimental design, analyses, and the content of the manuscript,
including material generated or revised with LLM assistance.
\par

{
    \small
    \bibliographystyle{ieeenat_fullname}
    \bibliography{main}
}

\clearpage
\appendix
\noindent This appendix provides additional results and
details that complement the main paper:
\begin{itemize}[leftmargin=*,itemsep=0pt,topsep=2pt]
\item \cref{sec:appendix_linear_probes}: frozen linear probing of encoder
embeddings on Pong and Dino.
\item \cref{sec:appendix_rollout_probes}: probing of predicted latents
from five-step autoregressive rollouts on Pong and Dino.
\item \cref{sec:implementation_details}: implementation details for the
image and video experiments, the evaluation protocol, and the component
ablation.
\item \cref{sec:limitations}: limitations.
\end{itemize}

\section{Linear Probing on Pong and Dino}
\label{sec:appendix_linear_probes}

\cref{tab:games_mlp} reports game-state decoding with residual MLP
probes. To measure linear decodability, \cref{tab:games_linear} reports
frozen linear probes trained on encoder image embeddings, using the same
evaluation protocol. Pong baseline results are taken from
\citet{motionjepa2026}, and Dino baseline results come from our reruns.

With linear probes, MotionJEPA obtains the lowest average NMSE on both
environments (0.038 on Pong and 0.174 on Dino), compared with 0.220 and
0.330 for TD+CARE. TD+CARE obtains the lowest errors on the Dino cactus
(0.384) and dinosaur (0.024) attributes. Together with the residual MLP
results in \cref{tab:games_mlp}, where TD+CARE is competitive with
MotionJEPA (0.006 versus 0.004 on Pong), this indicates that much of the
state information retained by TD+CARE is decodable nonlinearly rather
than linearly.

\begin{table*}[t]
\centering
\footnotesize
\setlength{\tabcolsep}{3pt}
\renewcommand{\arraystretch}{1.1}
\caption{\textbf{Frozen linear probing on Pong and Dino.}
We report image-embedding NMSE ($\downarrow$). Pong baseline results are
taken from \citet{motionjepa2026}, Table~5(a), and averaged over three runs;
Dino baseline results come from our reruns. Ours (TD+CARE) is averaged over
three training runs. We include ForwardOnly,
Random, LeWM variants, SMWM, and MotionJEPA. Lowest values among the
displayed methods at three-decimal precision are bold, including ties.}
\label{tab:games_linear}
\begin{tabular*}{\textwidth}{@{\extracolsep{\fill}}l*{10}{c}@{}}
\toprule
& \multicolumn{4}{c}{Pong} & \multicolumn{6}{c}{Dino} \\
\cmidrule(lr){2-5}\cmidrule(lr){6-11}
Method & Avg & Ball & Bats & Score & Avg & Cactus & Clouds & Dino & Hearts & Sky \\
\midrule
ForwardOnly & 0.965 & 0.999 & 1.000 & 0.899 & 0.911 & 1.002 & 0.999 & 1.001 & 1.001 & 0.239 \\
Random & 0.507 & 0.607 & 0.390 & 0.532 & 0.536 & 0.931 & 0.717 & 0.484 & 0.089 & \textbf{0.002} \\
SMWM & 0.651 & 0.945 & \textbf{0.001} & 1.037 & 0.665 & 0.703 & 1.000 & 0.041 & 0.956 & 0.083 \\
LeWM & 0.221 & 0.387 & 0.111 & 0.183 & 0.498 & 1.082 & 0.362 & 1.051 & 0.043 & 0.029 \\
LeWM-Time & 1.014 & 1.002 & 1.015 & 1.024 & 0.969 & 0.790 & 1.018 & 0.900 & 1.003 & 1.013 \\
LeWM-Detached & 0.251 & 0.538 & 0.105 & 0.137 & 0.539 & 1.083 & 0.422 & 1.049 & 0.089 & 0.096 \\
LeWM-Flat & 0.145 & 0.276 & 0.077 & 0.096 & 0.454 & 0.927 & 0.742 & 0.030 & 0.041 & 0.031 \\
MotionJEPA & \textbf{0.038} & \textbf{0.084} & 0.010 & \textbf{0.023} & \textbf{0.174} & 0.416 & \textbf{0.242} & 0.080 & \textbf{0.020} & 0.011 \\
\midrule
Ours (TD+CARE) & 0.220 & 0.257 & 0.140 & 0.266 & 0.330 & \textbf{0.384} & 0.595 & \textbf{0.024} & 0.054 & 0.027 \\
\bottomrule
\end{tabular*}
\end{table*}

\section{Predicted Rollout Probing on Pong and Dino}
\label{sec:appendix_rollout_probes}

To assess whether the predictor preserves state information over time, we
also probe predicted latents, following the protocol of
\citet{motionjepa2026}. For each eight-frame evaluation episode, the first
three frames are encoded as context, and the predictor is applied
autoregressively with a sliding window of three frames, conditioned on
ground-truth actions, to produce five predicted embeddings. Frozen probes
trained on these predicted embeddings decode the game state at each of the
five predicted steps. \Cref{tab:games_rollout} reports test NMSE for
residual MLP probes. Pong baseline results are taken from
\citet{motionjepa2026}, Table~1(b), using the same variants as
\cref{tab:games_mlp}; Dino results come from our baseline reruns.

\begin{table*}[t]
\centering
\footnotesize
\setlength{\tabcolsep}{3pt}
\renewcommand{\arraystretch}{1.1}
\caption{\textbf{Five-step predicted-rollout probing on Pong and Dino.}
We report NMSE ($\downarrow$) of frozen residual MLP probes trained on predicted
rollout embeddings, averaged over three runs. Pong uses four-frame
training sequences and Dino uses 32-frame sequences. Pong baseline results
are taken from \citet{motionjepa2026}, Table~1(b); Dino results
come from our baseline reruns. Avg is the NMSE over all evaluated state
dimensions of an environment, so it need not equal the mean of its attribute columns.
Best and second-best results at three-decimal precision are shown in bold
and underlined, respectively, including ties; -- denotes results not
available.}
\label{tab:games_rollout}
\begin{tabular*}{\textwidth}{@{\extracolsep{\fill}}l*{10}{c}@{}}
\toprule
& \multicolumn{4}{c}{Pong} & \multicolumn{6}{c}{Dino} \\
\cmidrule(lr){2-5}\cmidrule(lr){6-11}
Method & Avg & Ball & Bats & Score & Avg & Cactus & Clouds & Dino & Hearts & Sky \\
\midrule
ForwardOnly & 1.010 & 1.041 & 1.006 & 0.992 & -- & -- & -- & -- & -- & -- \\
Random & 0.554 & 0.721 & 0.478 & 0.507 & -- & -- & -- & -- & -- & -- \\
SMWM & 0.630 & 1.001 & \textbf{0.001} & 1.002 & 0.667 & 0.739 & 1.003 & 0.092 & 0.840 & 0.090 \\
LeWM & 0.138 & 0.471 & 0.020 & 0.009 & 0.330 & 0.980 & \underline{0.055} & 1.000 & 0.018 & \underline{0.011} \\
LeWM-Time & 0.868 & 0.507 & 1.002 & 1.002 & 0.710 & \textbf{0.119} & 1.004 & \textbf{0.022} & 0.956 & 1.003 \\
LeWM-Detached & 0.129 & 0.395 & 0.053 & 0.008 & 0.338 & 0.984 & 0.069 & 0.998 & 0.020 & 0.016 \\
LeWM-Flat & 0.054 & 0.183 & \underline{0.004} & \underline{0.007} & 0.349 & 0.812 & 0.542 & 0.059 & 0.012 & 0.016 \\
MotionJEPA & \underline{0.036} & \underline{0.122} & \underline{0.004} & \textbf{0.005} & \textbf{0.055} & 0.238 & \textbf{0.040} & 0.051 & \textbf{0.007} & \textbf{0.005} \\
\midrule
Ours (TD+CARE) & \textbf{0.017} & \textbf{0.036} & 0.005 & 0.014 & \underline{0.077} & \underline{0.222} & 0.098 & \underline{0.028} & \underline{0.011} & 0.019 \\
\bottomrule
\end{tabular*}
\end{table*}

On Pong, TD+CARE obtains the lowest average rollout NMSE (0.017, compared
with 0.036 for MotionJEPA), driven mainly by ball decoding (0.036 versus
0.122). On Dino, MotionJEPA obtains the lowest average NMSE (0.055),
and TD+CARE ranks second (0.077), with second-best errors on the cactus,
dinosaur, and heart attributes. For TD+CARE, rollout errors are higher
than encoder-embedding errors (0.017 versus 0.006 on Pong and 0.077 versus
0.043 on Dino; \cref{tab:games_mlp}), as expected for multi-step
prediction.

\section{Implementation Details}
\label{sec:implementation_details}

\myparagraph{Image backbones.}
For the image experiments, we follow the standard training protocol of each
self-supervised backbone (I-JEPA, I-JEPA+StoP, or DINOv2) and add the CARE
auxiliary classifier and difficulty-label construction described in
\cref{sec:methodology}. Difficulty labels are computed per target token
from the backbone's own alignment loss. The alignment-error threshold $\tau$
is initialized from the empirical $(1-\rho)$-quantile and subsequently
adjusted using feedback from the observed hard-prediction fraction to track
the desired proportion $\rho$. This implements an adaptive approximation to
the quantile-based partition in \cref{eq:energy_partition}. The auxiliary hardness classifier
is a 3-layer MLP trained jointly with the encoder using the backbone's
learning rate, without a separate classifier learning rate. Difficulty
labels are detached, so gradients reach the encoder only through the
classifier's input.

\myparagraph{Video backbone.}
For Pong, Dino, and BridgeData~V2, TD and CARE are added to LeWM. CARE
uses the next-frame prediction error of the pooled frame embedding
($P_v=1$), with the mean squared error over embedding coordinates as the
alignment error. The TD classifier receives the concatenated embeddings of
an anchor frame and either its successor (adjacent) or a frame at least
$G$ steps away within the same sequence (distant), with both classes
sampled with equal probability. Pong uses four-frame training sequences
and Dino uses 32-frame sequences.

\myparagraph{Evaluation protocol.}
All probes are trained from scratch on frozen embeddings; the encoder and
predictor receive no gradients during evaluation. NMSE is the mean
per-coordinate squared error divided by the variance of that coordinate
on the evaluation set, so a constant predictor of the mean attains an NMSE
of approximately one. On BridgeData~V2, the reported average weights the
position, orientation, and gripper groups 3:3:1.

\subsection{Ablation Configuration}
\label{sec:ablation_configuration}
The component ablation on BridgeData V2 compares LeWM, TD alone, CARE
alone, and TD+CARE using one matched training seed. All variants
use 10M four-frame clips and 78,125 updates at batch size 128.
Enabled loss weights are fixed at $\lambda_{\mathrm{care}}=1$ and
$\lambda_{\mathrm{temp}}=8$, with hard fraction $\rho=0.3$ and minimum
temporal gap $G=8$. Frozen probes are trained from scratch on 1M clips with
standardized targets (probe seed 43) and evaluated on 10K clips
(evaluation seed 46). Evaluation clips are
newly sampled from the training video sequences, rather than
held-out sequences. The combined configuration was selected using
validation results; loss weights were not independently tuned for each
variant.

\begingroup
\interlinepenalty=10000
\section{Limitations}
\label{sec:limitations}
Temporal discrimination assumes that temporal separation provides useful
information about scene changes; repeated states and nuisance variation
can weaken this relationship. CARE relies on alignment errors providing
informative supervision about weakly represented features. Features that
contribute little to these errors may receive limited benefit, and difficulty
classification may exploit cues unrelated to the attributes of interest.
Neither objective guarantees recovery of all task-relevant features.

Our evaluation also has practical limitations. The BridgeData~V2
component ablation uses a single training seed and evaluation clips
sampled from the training sequences, so small differences between
variants, such as those between TD and TD+CARE, should be interpreted with
caution. ImageNet-1K pretraining uses fewer seeds because of computational
cost. Finally, our evaluation primarily measures frozen-feature
decodability, leaving improvements in forecasting, planning, and control
to future work.

\endgroup

\end{document}